# LitchiCore: A Task-Oriented Physics Engine for Real-to-Sim-to-Real Robot Learning

**Litchi AI Team** · **Tsinghua University**

*"All models are wrong, but some are useful."*
— George E. P. Box

Jiankun Zhong, Kexu Li, Tianyu Xin, Wanqi Zhong, Jiakang Jin, Fanghao Li, Chuyang Ye, Zhuoran Li, Chenfeng Fu, Haoxi Ran, Haozhe Lou, Jun-Hai Yong, Bin Wang, Yiming Li

litchi-ai.com/core  github.com/Litchi-AI/LitchiCore

**Abstract** Simulation is to physical AI what a coding environment is to software agents: the place where ideas are run, tested, and improved. Its value depends on whether what a robot learns in simulation still works on real hardware, and that depends on whether the simulator captures the physics and sensing each task relies on. We present LitchiCore, the engine and development harness behind the Litchi simulators, built on two ideas. First, **physics is task-oriented**: for each task, we identify the physical mechanisms it requires, reuse the solvers that already model them, and add only what is missing. Second, **every model is grounded in a real-to-sim-to-real loop**: human demonstrations and sensor recordings calibrate the scene, contact, and sensor models; policies trained in simulation are tested on hardware; and the gaps they expose guide the next round of modeling. LitchiHarness records each step, so every result can be traced and reproduced. As the solver library grew across 75 tasks, the share of tasks that needed a new solver fell from 68% to 24%, and policies developed in LitchiCore succeeded in 99 of 120 held-out hardware trials across six tasks. LitchiCore is an early foundation we are opening to the community, so the physics library can grow with every new task.

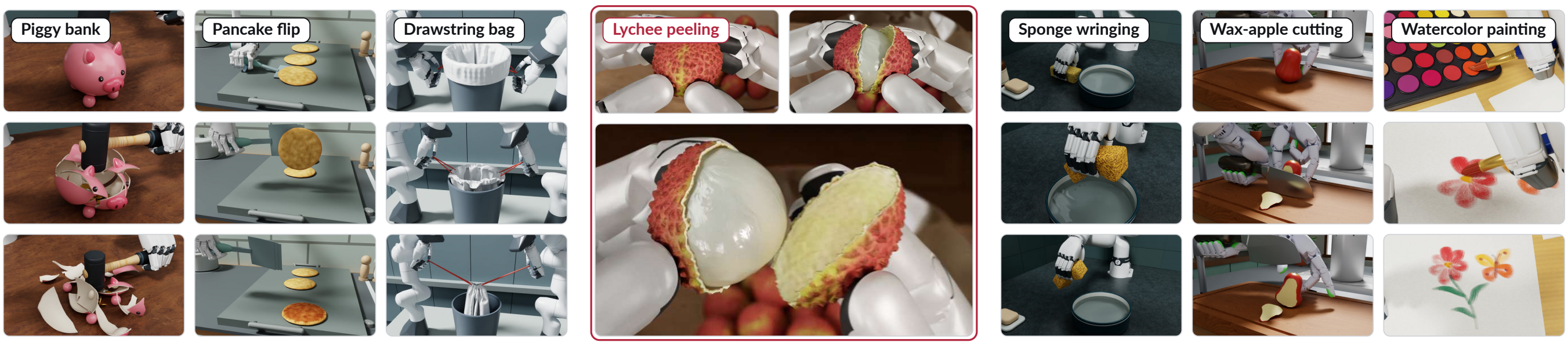

**Figure 1.** Motion and contact in seven LitchiCore tasks. Lychee peeling sits at the center: the rind splits (top) and opens to expose the flesh (bottom). On either side, each column follows one task from top to bottom—a piggy bank shattering, pancakes flipping in midair, and a drawstring bag cinching (left); a sponge soaked and wrung, a wax apple cut, and a watercolor painted (right). Frames are in chronological order; the time between frames varies with the action.

## 1 Introduction

Every major advance in robot learning has leaned on simulation. Rigid-body engines made model-based control practical [8, 24, 63, 67]. Later, GPU-parallel simulators turned reinforcement learning into a routine route to legged locomotion and in-hand dexterity [15, 20, 37, 46], and shared task suites made manipulation and embodied AI measurable [12, 28, 40, 53]. More recently, procedural generation, language models, and real-to-sim reconstruction have begun to build scenes automatically rather than by hand [14, 48, 68, 77], and coding agents now write rewards, tasks, and even missing physics [31, 35, 44, 69, 72]. Within the Litchi simulators [82], LitchiCore handles the lowest layer: fine-scale mechanisms and material models (contact and friction, fracture and tearing, flow and deformation) that decide whether a manipulation succeeds.

Yet what a simulator can teach is bounded by the physics it contains. Most engines center on rigid bodies with simple contact, while deformables, fluids, and fracture live in separate, specialized solvers [18, 19, 33]. Real tasks mix these effects freely. Peeling a lychee involves fracture of the rind, its separation from the flesh, and slip at the fingertips; dispensing glue couples flow through a nozzle with a deforming bead. A general-purpose engine cannot provide every such combination in advance. If the simulator lacks the one mechanism a task depends on, a policy trained in it learns the wrong behavior, no matter how many efforts are made within it. Sim-to-real successes so far either randomize what the model leaves out [26, 46, 66] or align simulation with real data for one robot and one skill [16, 34, 60, 68].

We take a ***task-oriented*** view. Rather than asking one engine to model all of physics, we ask what each task needs: which interactions decide its outcome, and which measurements can pin them down. Two goals follow. The first is to **scale task coverage**. When a task requires a mechanism the library lacks, such as attach-ment and detachment in tomato picking, coding agents help design, implement, and test a new solver or extend an existing one, and the result joins a shared library that later tasks reuse. The second is to **ground every model in a *real-to-sim-to-real* loop** [13, 56, 71]. Demonstrations and sensor recordings calibrate the scene, contact, and sensor models; policies trained in simulation are evaluated on hardware under matched conditions; and the discrepancies they reveal guide the next round of measurement and modeling. Existing work provides parts of this loop, including scene reconstruction and rendering-based data generation [14, 79], tactile simulation [1, 70], and differentiable parameter fitting [21, 59]. What is missing is the infrastructure that ties them together, so that the range of tasks a simulator supports grows together with evidence that its physics is right.

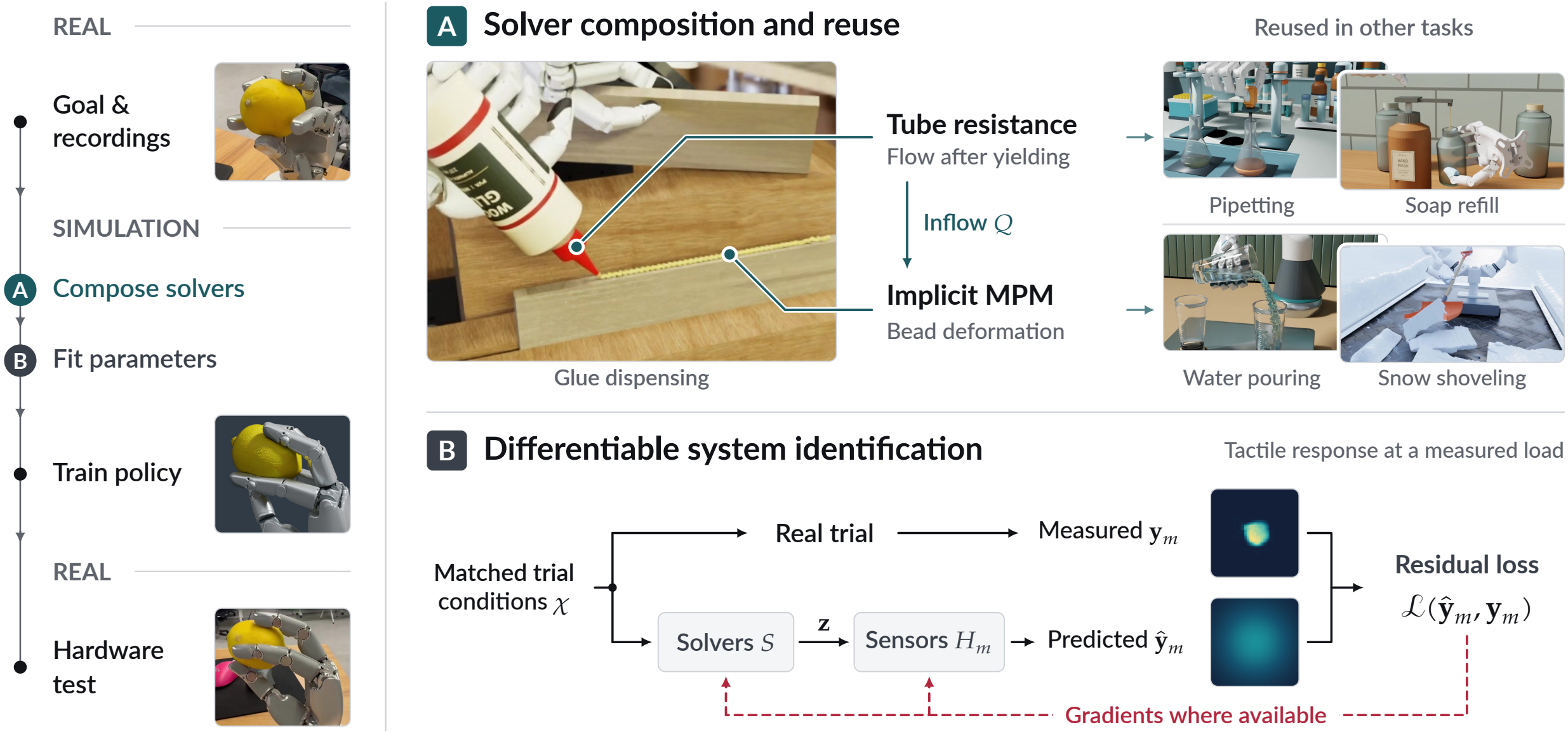

**Figure 2.** The real-to-sim-to-real workflow in LitchiCore. Task goals and robot recordings guide the choice of physics solvers (A): the tube-resistance and implicit MPM solvers composed for glue dispensing are reused in other tasks. We then fit scene and sensor parameters by comparing real and simulated readings under matched commands (B), train a policy in simulation, and test it on hardware. LitchiHarness coordinates and records every stage.

We present **LitchiCore**, task-oriented simulation infrastructure and a development harness for real-to-sim-to-real robot skills (Fig. 1). LitchiCore connects task-specific physical models and solvers to shared sensing and learning interfaces. **LitchiSim** builds task environments from reusable physical solvers and sensor models. **LitchiMimic** provides parallel environments for policy training with the observation and command interface used on the robot. **LitchiHarness** brings all the components together by coordinating scene construction, alignment, training, evaluation, and export. Figure 2 shows how they form one real-to-sim-to-real workflow.

Across manipulation tasks with varied physical interactions and sensing requirements, we evaluate physical task success and the effects of task-specific solvers. This work makes three contributions, summarized below:

- **Task-oriented physical infrastructure.** A solver-neutral framework gives task-specific solvers and environments shared sensing and learning interfaces.
- **Multisensor Real2Sim2Real with differentiable calibration.** Human demonstrations and physical measurements constrain geometry, dynamics, and sensor responses, and differentiable refinement matches simulated responses to real ones.
- **A harness for scalable skill development.** Recorded operations, versioned evidence, and reusable interfaces make model and policy updates repeatable as the number of tasks grows.

**A foundation to build on together.** LitchiCore lays a foundation; it is not a finished simulator. Its library holds the mechanisms that our first 75 tasks required, and real-world tests so far cover a first set of six tasks. No single team can model the physics of everyday life. We will therefore release LitchiCore as open source and invite the community to scale physics with us: bring the tasks you care about, contribute the measurements and solvers they need, and help test them on real robots. Each contribution makes the next task cheaper to build and its physics easier to trust, much as shared executable environments and benchmarks accelerated progress on software agents [22, 76].

## 2 Related Work

**Physics simulation for robot learning.** General-purpose engines model articulated rigid bodies with contact [8, 24, 63, 67, 73], and GPU kernel compilers and parallel simulators scale them to thousands of environments [11, 36, 37, 41, 62, 80]. Deformables, granular media, and fluids are usually handled by dedicated methods such as the material point method [18, 61] and smoothed particle hydrodynamics [42], often inside task-specific benchmarks [19, 33]. Many effects that decide everyday manipulation are well characterized in mechanics yet absent from these engines: friction that falls from its static toward its dynamic value as slip speed grows [52], or tearing and delamination governed by bilinear traction–separation laws [3]. LitchiCore builds on Warp [36], is compatible with Newton [64], and adds such laws as solvers when a task first needs them—speed-dependent friction for in-hand lemon rotation, cohesive interfaces for banana peeling (Sec. 5.3)—after which every later task can reuse them directly.

**Real-to-sim reconstruction and identification.** Real-to-sim pipelines recover workspace geometry [14, 68] and articulation [7, 27], build similar but varied scenes [9], or adapt recorded demonstrations to new object poses [38, 79]. Matching dynamics is harder. Domain randomization trains over parameter ranges wide enough to contain reality [15, 46, 66]; system identification infers parameter distributions from trajectories [5, 50, 65], probes actively to separate competing values [39, 60], or learns a residual correction from real rollouts [16]; differentiable simulation fits parameters from video [21] or, in DexNinja [34], couples a differentiable cutting simulator with visual–tactile teleoperation to generate training data for dexterous food cutting. These methods tune the parameters of a fixed model. LitchiCore also asks whether the model contains the right mechanisms: it compares responses under identical commands, adds state when no parameter setting fits, and chooses the measurements that separate models whose predictions would differ for the policy.

**Tactile and multisensor simulation.** Tactile simulators predict contact images or marker motion [1, 58, 70, 75]; Narang et al. [43] fit a finite-element BioTac model to indentation measurements, and DiffTactile [59] estimates material and contact parameters from forces and marker displacements. LitchiCore separates scene dynamics from sensor response: it differentiates through the active tactile sensor branches with Newton’s contact sequence held fixed, whereas friction and compliance require scene derivatives or new rollouts.

**Agentic and generative simulation.** Language models generate task programs [69], propose tasks, environments, and training signals [72], and revise rewards from training statistics [35]. Procedural and generative models build scenes and interactive worlds [2, 45, 48, 77]. More recent agents assemble simulations from video [51, 71], run self-improving real-to-sim-to-real loops [13], automate reinforcement-learning workflows in simulation [29], learn residual physics from experiments [31], and co-design robot hardware and programs [44]; STRING [4] rehearses a single human demonstration in a multiphysics engine and abstracts reusable physical schemas from that experience; RoboSimStudio [6] gives human operators an interactive real-to-sim toolkit with force feedback. Most of these systems build or tune a world for one task at a time. In LitchiCore, agents assist in adding missing state or interaction laws, each addition must agree with physical measurements before other tasks may reuse it, and what they build accumulates in one library.

**Policy learning and transfer.** Policies trained in simulation have reached hardware in legged locomotion [20, 26], in-hand reorientation [15, 46], and tool manipulation [23]. Their transfer rests on a few recurring ingredients: randomization over what the simulator cannot pin down [15, 66]; privileged training, in which an asymmetric critic or a teacher sees simulator state that the deployed actor must infer from its sensors [26, 47]; and online adaptation from the observation history [26]. Policies also take many forms. They imitate expert actions [49], track retargeted or reference motions [10, 25, 32], or run as executable programs that branch on sensor feedback [17, 30], and they can be corrected after deployment, from language [57, 81] or by agents that diagnose failures and reuse verified corrections without retraining [78]. In these works the simulator is held fixed, and a transfer failure is absorbed by more randomization, more adaptation, or more data. LitchiCore treats the failure as evidence: matched replays and versioned records attribute it to the physical model, the sensor calibration, or the policy, and only that component is revised. Learned and code-based policies share one task contract and are tested under the same protocol.

## 3 Problem Formulation

We consider a robot task defined by its admissible initial conditions, sensor channels, command limits, and success criteria. Given a small set of recorded executions, the goal is a simulator in which policies can be trained and evaluated, and whose predictions about the task carry over to hardware. Figure 3 summarizes this section: recordings alone leave the physics ambiguous (a), and two validation levels progressively widen the range of actions for which the simulator is trusted (b).

Across tasks, we also ask whether reusing physical models reduces the effort of building and validating each new simulator as the library grows.

### 3.1 Inputs and Unknowns

**Inputs.** For each task we are given (i) the task description, (ii) human demonstrations recorded with third-person and egocentric video, and (iii) sensor recordings such as tactile, force, and pressure signals. Third-person video establishes the workspace layout and tracks hands and objects in a common frame; egocentric video exposes contacts that the hands occlude. In lychee peeling, the external view shows how the fruit rotates, while the egocentric view shows where the fingers lift the rind; together they distinguish newly exposed flesh from a peeled region that has rotated into view.

**Unknowns.** A simulator is described by the set of physical mechanisms $\mathcal{M}$ it represents (its solvers and interaction laws), scene parameters $\boldsymbol{\theta}_{\text{scene}}$ (geometry, inertia, material and contact constants), and sensor parameters $\boldsymbol{\theta}_m$ for each modality $m$. Calibration adjusts the parameters but cannot add a mechanism that $\mathcal{M}$ lacks. Choosing $\mathcal{M}$ is therefore part of the problem rather than a preprocessing step. The final unknown is a policy $\pi$ that succeeds on new instances of the task.

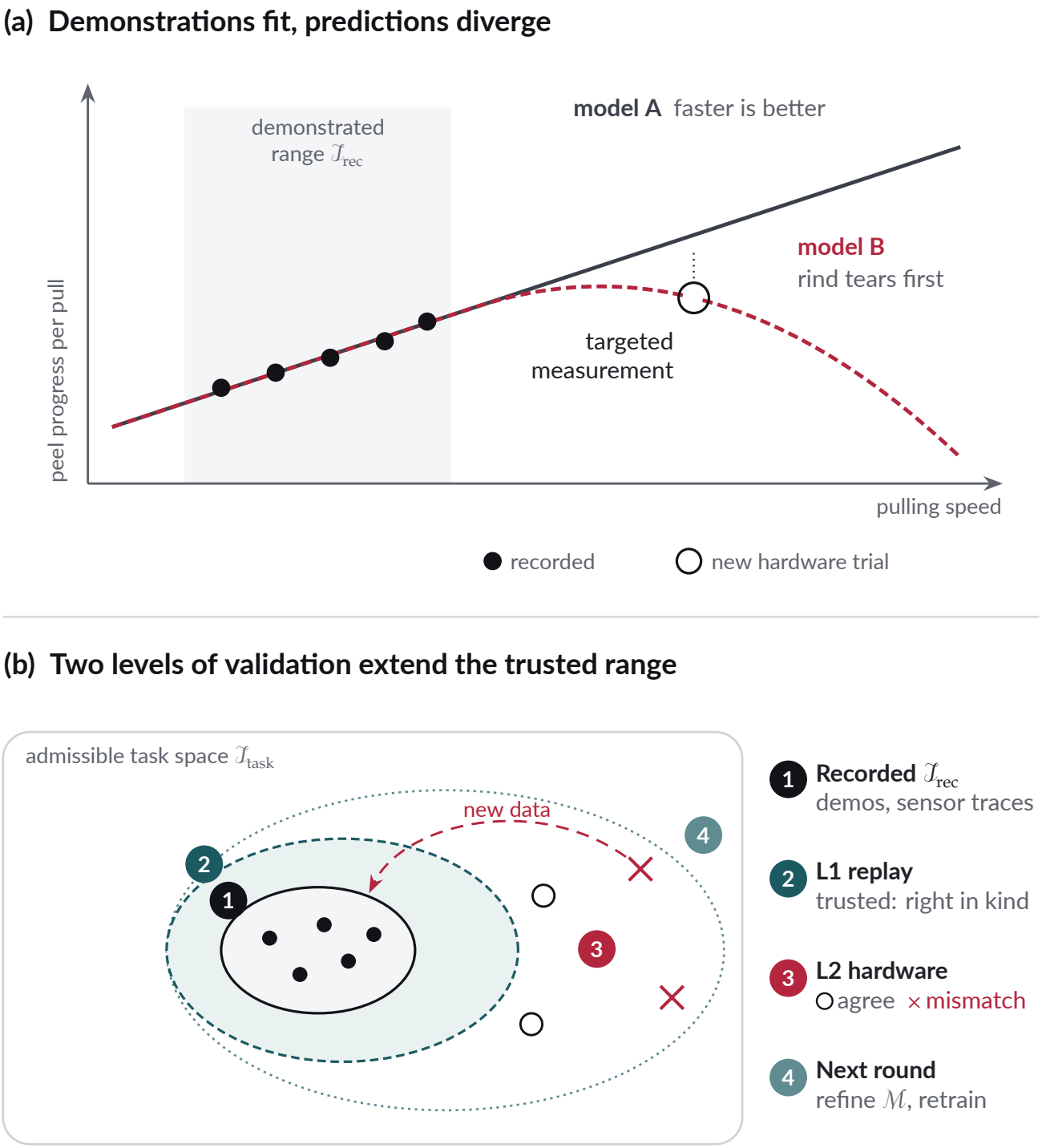

**Figure 3.** From recordings to a trusted simulator. (a) Two models reproduce every demonstrated pull equally well, yet disagree at higher speeds; a targeted hardware trial tells them apart (Secs. 3.2–3.4). (b) One round of validation in the space of admissible actions. Recorded trials (1) are reproduced by replay, so the simulator is trusted near them (2, L1). The frozen policy then acts on hardware (3, L2): some actions agree with simulation, others reveal mismatches. Mismatches become new data, the model is refined, and the trusted range grows (4) (Sec. 3.5).

### 3.2 Action-Conditioned Consistency

Simulation is useful to a robot because it predicts the consequences of actions before they are executed. Let $\mathcal{F}_{\text{real}}$ and $\mathcal{F}_{\text{sim}}$ map an initial condition $c$ and an action sequence $\mathbf{u}$ to the resulting observation trajectories on hardware and in simulation. Under matched initial conditions and identical actions, we define the sim-to-real gap between them as

$$\Delta(c, \mathbf{u}) = d\big(\mathcal{F}_{\text{real}}(c, \mathbf{u}), \mathcal{F}_{\text{sim}}(c, \mathbf{u})\big), \tag{1}$$

where $d$ compares the magnitude, spatial distribution, and timing of task-relevant observations. Two physically different models are thus equivalent for a task if their observable responses agree to the precision the task requires; which physical properties must be reconstructed accurately follows from how strongly they affect these observable responses.

### 3.3 Predictive Range

A simulator that reproduces every demonstration can still mislead policy optimization. Suppose a lychee is peeled at several demonstrated pulling speeds. The simulator may predict that pulling faster shortens the task, whereas on the robot a faster pull tears the rind before it separates from the flesh, forcing a regrasp (Fig. 3a). Policy learning needs reliable predictions at unobserved speeds, both within the demonstrated range (*interpolation*) and beyond it (*extrapolation*).

**Table 1.** Two levels of validation. Level 1 checks that a mechanism is right in kind; level 2 checks that it is right in amount under the actions a policy actually takes.

| Level | Comparison | Coverage here |
| --- | --- | --- |
| 1. Replay consistency | Simulated and recorded responses under the same commands; review of rollouts against demonstrations | every solver, before reuse |
| 2. Hardware transfer | Task outcomes of one frozen policy in simulation and on the robot, under matched conditions | 6 tasks, 120 held-out trials |

Let $\mathcal{I}_{\text{task}}$ be the set of admissible pairs $(c, \mathbf{u})$ for a task and $\mathcal{I}_{\text{rec}} \subseteq \mathcal{I}_{\text{task}}$ the pairs observed during reconstruction. The ideal objective is

$$\Delta(c, \mathbf{u}) \leq \varepsilon_{\text{task}}, \quad \forall\, (c, \mathbf{u}) \in \mathcal{I}_{\text{task}}, \tag{2}$$

where $\varepsilon_{\text{task}}$ is the largest observation discrepancy that the task can tolerate during execution.

### 3.4 Identifiability

Agreement on $\mathcal{I}_{\text{rec}}$ can leave the mechanisms that govern unseen interactions underdetermined. A successful peel shows that the rind withstands the separation force under the demonstrated conditions, but not how close it is to tearing. Two models can reproduce the same motion and force history and still disagree at higher pulling speeds. Resolving the ambiguity requires measurements aimed at the mechanism responsible: tactile slip detection lets forces measured under a secure grasp bound the separation resistance, and controlled pulls that induce tearing bound the strength of the rind. The same reasoning applies across domains. Thermal measurements constrain heat transfer, pressure measurements constrain pneumatic responses, and inertial measurements constrain motion. What to measure is decided by which uncertainties change the predicted consequences of actions.

### 3.5 Two Levels of Validation

Equation (2) cannot be checked directly: $\mathcal{I}_{\text{task}}$ is unbounded, and hardware trials are costly. We therefore validate at two levels (Table 1, Fig. 3b).

**Level 1: replay consistency.** Recorded commands are replayed from matched initial conditions, and the simulated responses are compared with held-out recordings and with the demonstrations. This tests Eq. (1) on and near $\mathcal{I}_{\text{rec}}$ and establishes that a mechanism is right in kind, for example that the rind tears where and when it should. Every solver must pass this level before any other task may reuse it.

**Level 2: hardware transfer.** A policy trained in simulation is frozen and executed on hardware under the same contract. Its actions generally lie outside $\mathcal{I}_{\text{rec}}$, so this level tests whether forces, slip onset, and timing are right in amount where the policy needs them. It is the strictest test and the hardest to scale.

**Closing the loop.** Discrepancies found at level 2 become new observations: they enlarge $\mathcal{I}_{\text{rec}}$, expose the mechanism to refine, and are followed by retraining in the revised simulator. This report describes the complete loop. Level 1 gates every solver in the library, while level 2, which closes the loop on hardware, currently covers six tasks (Sec. 6.1). Extending it to more tasks is the focus of our next phase and of a shared real-world testbed built with the community.

# 4 LitchiCore Infrastructure

LitchiCore integrates physics modeling, policy learning, and hardware evaluation through a shared observation and command interface (Fig. 2). Its infrastructure comprises three components.

- **LitchiSim** builds on Warp and is compatible with Newton [64]. It provides an extensible library of physical solvers that can be composed and reused across tasks. When a required interaction is missing, we extend existing solvers or implement new ones.
- **LitchiMimic** supports parallel policy learning in simulation using the observation and command interfaces available on the physical robot.
- **LitchiHarness** coordinates scene construction, calibration, training, evaluation, and deployment. It tracks model and policy versions, configurations, and experimental results across successive Real2Sim2Real iterations. We validate the simulator by comparing observations under identical commands and evaluate policy transfer by comparing task outcomes under the same frozen policy. Physical discrepancies guide subsequent model and policy refinement.

# 5 Method

LitchiCore implements the loop of Sec. 3 in five steps, following Fig. 2: fix a contract shared by simulation and hardware (Sec. 5.1); determine which mechanisms the task needs and whether the library already provides them (Sec. 5.2); construct the missing ones as task-oriented solvers (Sec. 5.3); calibrate scene and sensor models against recordings (Sec. 5.4); and train policies whose transfer is evaluated on hardware (Sec. 5.5).

We use ice-cream dispensing as a running example. To stop at a target portion, the robot must anticipate how much will leave the nozzle *after* it releases the lever. Two lever histories can reach the same fill level and lever position yet leave different pressure in the chamber, so the same release command may yield the right portion in one case and overfill the cup in the other. The simulator must therefore carry state that the robot cannot observe directly, such as the pressure inside the chamber.

## 5.1 Task Contract and Policy Interface

The task contract formalizes the task definition of Sec. 3. It specifies admissible initial conditions, sensor channels, robot commands and their limits, the reward, and the criteria for success, failure, and termination. It is the single interface shared by simulation and hardware. At control step $t$, an observation map $\Phi$ combines the available readings $o_{0:t}$ and past commands into the policy input $h_t$; the policy samples an action $a_t$, and a command map $G$ enforces the command limits:

$$
\begin{aligned}
h_t &= \Phi(o_{0:t}, u_{0:t-1}), \\
a_t &\sim \pi(\cdot \mid h_t), \qquad u_t = G(a_t, u_{t-1}).
\end{aligned}
\tag{3}
$$

At reset ($t = 0$), the history $u_{0:-1}$ is empty, and $G$ takes as its previous command $u_{-1}$, the robot’s initial command when the episode starts. Simulation and hardware share channel order, timing conventions, preprocessing, and $G$. A sensor used only for calibration may constrain the model without becoming a policy input.

## 5.2 Diagnosing Missing Physics

Calibration changes parameters within a model; it cannot create a dependence that the model does not represent. For each interaction a task relies on, we therefore ask three questions in order.

(1) **Does calibration suffice?** If the replay error falls below $\varepsilon_{\text{task}}$ after fitting existing parameters, no new physics is needed. A dispenser model that overestimates the flow rate is corrected by calibrating the flow resistance.

(2) **Is a state or law missing?** A structured residual that survives calibration indicates a missing variable or interaction law. Discharge after release depends on the history of lever motions even at equal fill level and lever position, so no choice of parameters lets a model driven by those two quantities reproduce it. We add effective chamber air pressure as a state variable and test the choice by varying the interval between presses and comparing predicted and measured discharge.

(3) **Does the library already provide it?** Separating chamber dynamics from lever and outlet geometry lets one pressure law serve several devices, with chamber volume and flow resistance calibrated per device. Only mechanisms absent from the library are implemented anew (Sec. 5.3).

As the library grows, more tasks are covered by recombining existing solvers, and new implementation is reserved for mechanisms that no earlier task required, a trend we quantify in Sec. 6.2.

## 5.3 Task-Oriented Solver Construction

**Decomposing a demonstration.** We split a demonstration into interactions. For each, we identify the motion applied by the operator, the bodies that transmit the resulting loads, and the physical response that guides the next action. Video shows where the fingers move and when an object begins to slip; an operator who feels resistance change before slip becomes visible can indicate where contact forces or deformation should be measured.

**Composing and extending solvers.** With the help of coding agents, we select solvers from Newton [64] and couple them with existing LitchiSim components through the physical quantities they share. A contact solver, for example, supplies loads to a tactile model, while a fracture model determines which parts of a shell can still carry those loads. When the assembled model cannot represent a required response, we extend an interaction law or introduce additional physical state. The result is checked at level 1 (Sec. 3.5) by replaying the demonstrated motion and comparing predicted responses with physical observations.

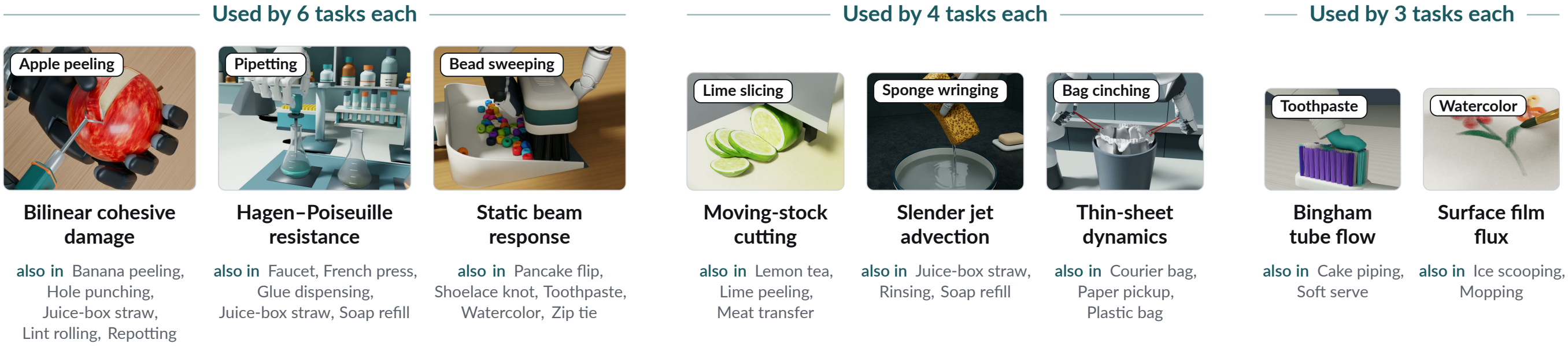

**Figure 4.** Reuse of physical mechanisms across tasks: the eight most widely used LitchiCore solvers across the 75 tasks. Each tile shows one solver in a representative task (pill), with tile area proportional to the number of tasks that use it by default; the tasks listed below it reuse the same implementation.

**Reuse across tasks.** Figure 4 shows solver reuse across 75 registered tasks, and Fig. 5 shows the full distribution over all 35 solvers. A solver is identified by a transferable physical prediction that can be checked independently; coupled substeps such as thin-sheet drag and elasticity are grouped, native engine features are excluded, and a task is counted once per solver it uses by default. The eight most widely used solvers together cover 31 distinct tasks and carry 36 of the 70 task–solver uses (51%), while 20 solvers so far serve a single task. Bilinear cohesive damage, Hagen–Poiseuille tube resistance, and static beam response are the most common, at six tasks each; the same beam model predicts bristle compliance in a handheld brush for sweeping beads, a toothbrush, and a paintbrush.

The two case studies below illustrate two forms of extension. In-hand lemon rotation refines how forces develop at existing contacts; banana peeling must additionally track how material connectivity changes as the peel separates and tears.

### 5.3.1 Case Study: Friction in Lemon Rotation

In-hand rotation requires the fingers to transmit sufficient tangential force to turn the lemon while maintaining a stable grasp. This interaction depends on both local compliance and the variation of friction with slip speed. We retain the fruit's rigid-body dynamics and fixed convex collision geometry and represent these effects at the fingertip contacts.

We extend Newton's MuJoCo-Warp solver to compute the normal stiffness $k$ and friction coefficient $\mu$ at each contact as

$$
\begin{aligned}
k &= \frac{2rE_p}{1-\nu^2}, \\
\mu(s) &= \mu_d + (\mu_s - \mu_d)\exp\left[-(s/v_0)^2\right].
\end{aligned} \tag{4}
$$

Here $r$ is the effective fruit radius, $\nu$ is an assumed Poisson ratio, and $E_p$ sets the stiffness scale. We convert $k$ and the contact damping into compliant constraint parameters. As the tangential slip speed $s$ increases, the friction coefficient transitions from $\mu_s$ toward $\mu_d$ at a characteristic speed $v_0$.

During training, we sample $E_p, \mu_s, \mu_d, v_0$ once per environment and hold them fixed within each rollout, while updating $\mu$ according to the instantaneous slip speed at each contact. This dependence also determines which physical measurements are informative for calibration. Since $\mu(0) = \mu_s$ for any choice of $\mu_d$ and $v_0$, identifying the speed dependence requires observations during sliding at different speeds.

### 5.3.2 Case Study: Fracture in Banana Peeling

In banana peeling, the consequence of a pull depends on which material bonds remain intact. As long as a lifted strip remains connected to the surrounding peel, pulling it can advance the peel front. If the strip tears off, the robot must grasp a new edge. Predicting these outcomes requires distinguishing separation of the peel from the flesh from tearing within the peel itself.

We represent these two mechanisms through separate cohesive interfaces. The peel is a deformable shell with cohesive constraints between adjacent triangles, allowing cracks to propagate along any shared edge. A second cohesive interface bonds the shell to a compliant foundation representing the flesh.

At each shell edge, we combine tensile, shear, and bending reactions into an effective opening $\delta(t)$. To capture irreversible damage, we retain the largest opening reached during the interaction, $\bar{\delta}(t) = \max_{0 \le j \le t} \delta(j)$. For a bilinear traction–separation law with stiffness $K$, peak traction $\sigma_p$, and fracture energy per unit area $G_c$, softening begins at $\delta_0$ and separation is complete at $\delta_f$, where

$$
\delta_0 = \frac{\sigma_p}{K}, \qquad \delta_f = \frac{2G_c}{\sigma_p}, \qquad \delta_f > \delta_0. \tag{5}
$$

As $\bar{\delta}(t)$ increases between these thresholds, the edge progressively loses cohesive and bending resistance. Closing the crack cannot restore the damaged bond. The peel–flesh interface follows its own irreversible bilinear

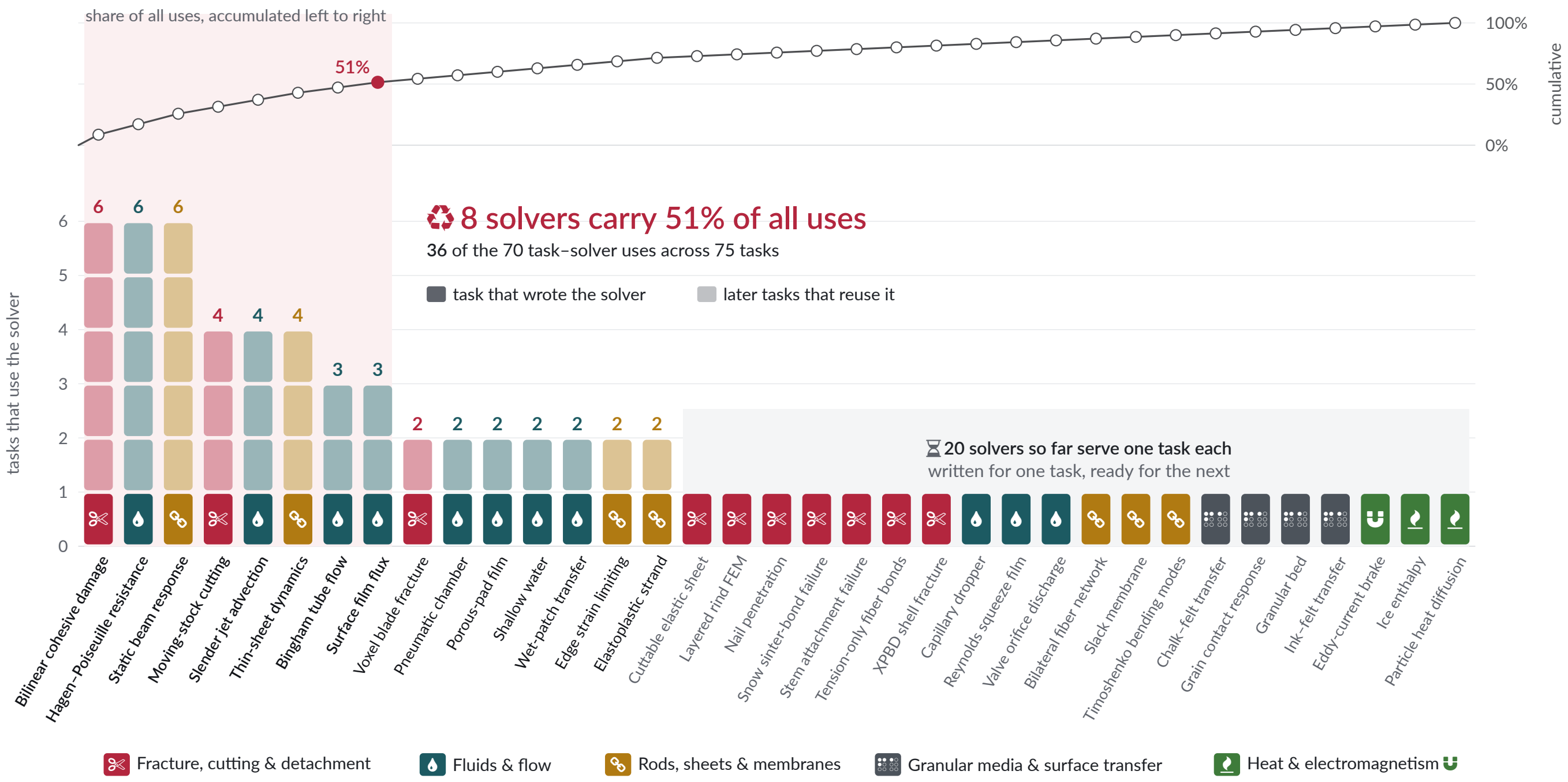

**Figure 5.** Distribution of solver reuse over the 75 tasks. Each bar is one of the 35 custom LitchiCore solvers, ordered by the number of tasks that use it by default, and each block is one task: the task that wrote the solver sits at the bottom (dark, with an icon for its physical family) and later tasks that reuse it are stacked above (light). Top: cumulative share of all 70 task–solver uses (each task counts once per solver it uses; the 24 tasks with no custom solver count zero). The eight solvers of Fig. 4 (shaded) account for 51% of all uses; 20 solvers so far serve a single task.

law, allowing a strip to separate from the flesh while remaining connected to the surrounding peel.

To account for the fibrous structure of the peel, we vary $\sigma_p$ and $G_c$ with local fiber orientation so that tearing across fibers requires greater peak traction and fracture energy than tearing along them. This directional dependence remains qualitative pending calibration against tissue measurements.

## 5.4 Multisensor Simulation and Calibration

**Separating scene and sensor.** A simulator can reproduce a recorded tactile signal and still predict the wrong onset of slip. During in-hand lemon rotation, for example, an underestimated sensor gain can mask an overestimate of the normal force. The simulated grasp may then sustain a tangential load that causes the real lemon to slip. To distinguish these sources of error, LitchiSim models scene dynamics and sensor response separately, as in prior work on differentiable visual and tactile simulation [21, 59]. Let $\chi$ specify the initial conditions, commands, and acquisition settings of a trial. The coupled solvers $S$ predict a shared trajectory of physical quantities $\mathbf{z}$, from which each sensor model $H_m$ predicts the readings of modality $m$ via

$$
\begin{aligned}
\mathbf{z} &= S(\chi; \boldsymbol{\theta}_{\text{scene}}), \\
\hat{\mathbf{y}}_m &= H_m(\mathbf{z}, \chi; \boldsymbol{\theta}_m).
\end{aligned}
\tag{6}
$$

Here $\boldsymbol{\theta}_{\text{scene}}$ and $\boldsymbol{\theta}_m$ denote the scene and sensor parameters, respectively.

**Adding a modality.** For a new modality, we first ask whether $\mathbf{z}$ contains the quantities its sensor model requires. A pressure transducer can use the chamber pressure already computed for dispenser flow (Sec. 5.2), so only the sensor response needs to be modeled. A thermal camera in a soldering task requires a surface temperature field. If this field is absent, we add a heat transfer model. Predicting where molten solder flows and when it solidifies further requires coupling heat transfer, material motion, and phase change.

**Calibration protocol.** We use hardware recordings to constrain both parts of Eq. (6). We first measure scene geometry, estimate object poses and motion from demonstrations, register sensors to the robot frame, and match camera intrinsics. We then replay the recorded commands from matched initial conditions and compare corresponding signals in common units on a shared time axis. Shifting each trace independently could conceal an error in the timing of a tactile cue relative to the visible onset of slip.

We fix directly measured parameters and fit only those constrained by the recordings. For each block of unknowns $\boldsymbol{\theta}$, we hold the remaining parameters fixed, stack predicted and measured readings across trials, times, and channels, and solve

$$
\hat{\boldsymbol{\theta}} \in \underset{\boldsymbol{\theta} \in \Theta}{\arg\min} \, \tfrac{1}{2} \| \hat{\mathbf{y}}(\boldsymbol{\theta}) - \mathbf{y} \|_W^2. \tag{7}
$$

The set $\Theta$ specifies parameter bounds. In $\|x\|_W^2 = x^\top W x$, fixed nonnegative diagonal weights account for chan-nel scales and mask invalid samples. We use bounded gradient updates where we have verified a differentiable path from the fitted parameters to the readings and bounded search otherwise. For parameters unconstrained by the data, we retain the prior values and record their sources.

**Gradients and search.** The distinction between scene and sensor parameters determines which derivatives we need. For dense tactile sensing, we distribute contact loads over nearby sensing elements and model deformation, optical readout, and temporal response. To calibrate the readout, we hold Newton's predicted contact locations and loads fixed and differentiate through the active branches of the sensor model. Fitting friction or compliance also requires accounting for changes in contact, either by differentiating through the scene solver or by rerunning it for each candidate setting.

**Choosing informative measurements.** The value of an additional measurement depends on which predictions matter for control. If several parameter settings fit the recordings but disagree on the response to a command the policy may issue, we choose a sensor or motion for which the predicted readings differ by more than the measurement noise.

For the lemon, an independent force measurement during a fingertip press lets us calibrate tactile gain under a known load. To distinguish friction laws that agree at rest (Eq. (4)), we can instead vary slip speed at a fixed normal load and compare tangential forces. We can then test the calibrated model on a held-out rotation command by comparing when slip begins and when the policy receives the tactile cue in each domain.

### 5.5 Policy Learning and Transfer

Before training, the calibrated simulator is checked by replaying commands from independent hardware trials (level 1). Policies are then developed in simulation and evaluated on hardware (level 2), receiving the same observation modalities and issuing commands through the same interface (Eq. (3)) in both domains.

**Learned policies.** We train policies in parallel simulated environments with randomized initial conditions and physical parameters. The actor selects joint targets from the observation history $h_t$, while the critic can access the full simulator state and environment parameters during training. We use proximal policy optimization [55] with generalized advantage estimation [54]. For dexterous motion tracking, we additionally fit a differentiable dynamics model to simulated transitions and optimize the policy through short differentiable rollouts [32].

**Code-based policies.** Code-based policies encode control decisions and transitions between task stages explicitly [17, 30]. For example, a dispensing policy must account for liquid that continues to enter the cup after release. It releases the dispenser when the estimated mass in the cup plus the predicted residual discharge reaches the target mass. Without a pressure sensor, the policy estimates this discharge from the visible stream and previous commands.

**Transfer evaluation.** We evaluate the same frozen policy in simulation and on hardware under matched initial conditions, observation conventions, action limits, and success criteria. The policy responds independently to feedback in each domain, allowing differences in simulated and physical interactions to affect task outcomes.

**Attributing failures.** LitchiHarness records the simulation configuration, sensor settings, policy version, and execution history for each trial. Replaying a failed trial in simulation localizes the component to refine. In dispensing, an error in predicted discharge suggests revisiting the flow model. Accurate discharge with delayed visual feedback suggests a sensor timing error. Consistent overfilling in both domains suggests revising the release rule itself rather than the physical model.

## 6 Experiments

We evaluate LitchiCore on three questions. **Q1:** Do policies trained in LitchiCore succeed on hardware? This is the level-2 test of Sec. 3.5, which we run on six manipulation tasks. **Q2:** As tasks accumulate, how often does a new task still require a new solver? **Q3:** Does access to the solver library shorten the time coding agents need to build a simulation that meets the requirements?

### 6.1 Q1: Hardware Transfer

**Tasks and policies.** Figure 6 shows the six tasks, each executed on hardware and in simulation. We trained reinforcement-learning (RL) policies for in-hand lemon rotation and cucumber peeling (Sec. 5.5). For box scanning, tomato picking, ice cream scooping, and lemon tea preparation, code-based policies use sensor feedback to select actions and switch between stages.

**Calibration before policy development.** Matching final states is not enough. Under identical finger commands, a lemon can reach the same final orientation in simulation and on hardware yet begin to slip earlier on the robot, so a grasp correction timed to the simulated slip would arrive too late. We therefore calibrated each simulator against sensor traces over the whole interaction (Sec. 5.4). Guided by human demonstrations, coding agents selected interactions for calibration, replayed the recorded commands in simulation, and fitted only the parameters those measurements constrain, using gradi-ents of the trace error where a differentiable path exists and bounded search elsewhere. Each fit was checked on independent recordings, which is level 1 of Sec. 3.5. Where discrepancies persisted, further measurements and human feedback guided revisions to the model.

**Table 2.** Full-task success on hardware over held-out trials. The pooled rate weights every trial equally.

| Policy | Task | Successes/trials | Rate |
| --- | --- | ---: | ---: |
| RL | In-hand lemon rotation | 30/30 | 100% |
| | Cucumber peeling | 19/20 | 95% |
| Code-based | Box scanning | 8/10 | 80% |
| | Tomato picking | 14/20 | 70% |
| | Ice cream scooping | 19/20 | 95% |
| | Lemon tea preparation | 9/20 | 45% |
| **All tasks** | | **99/120** | **82.5%** |

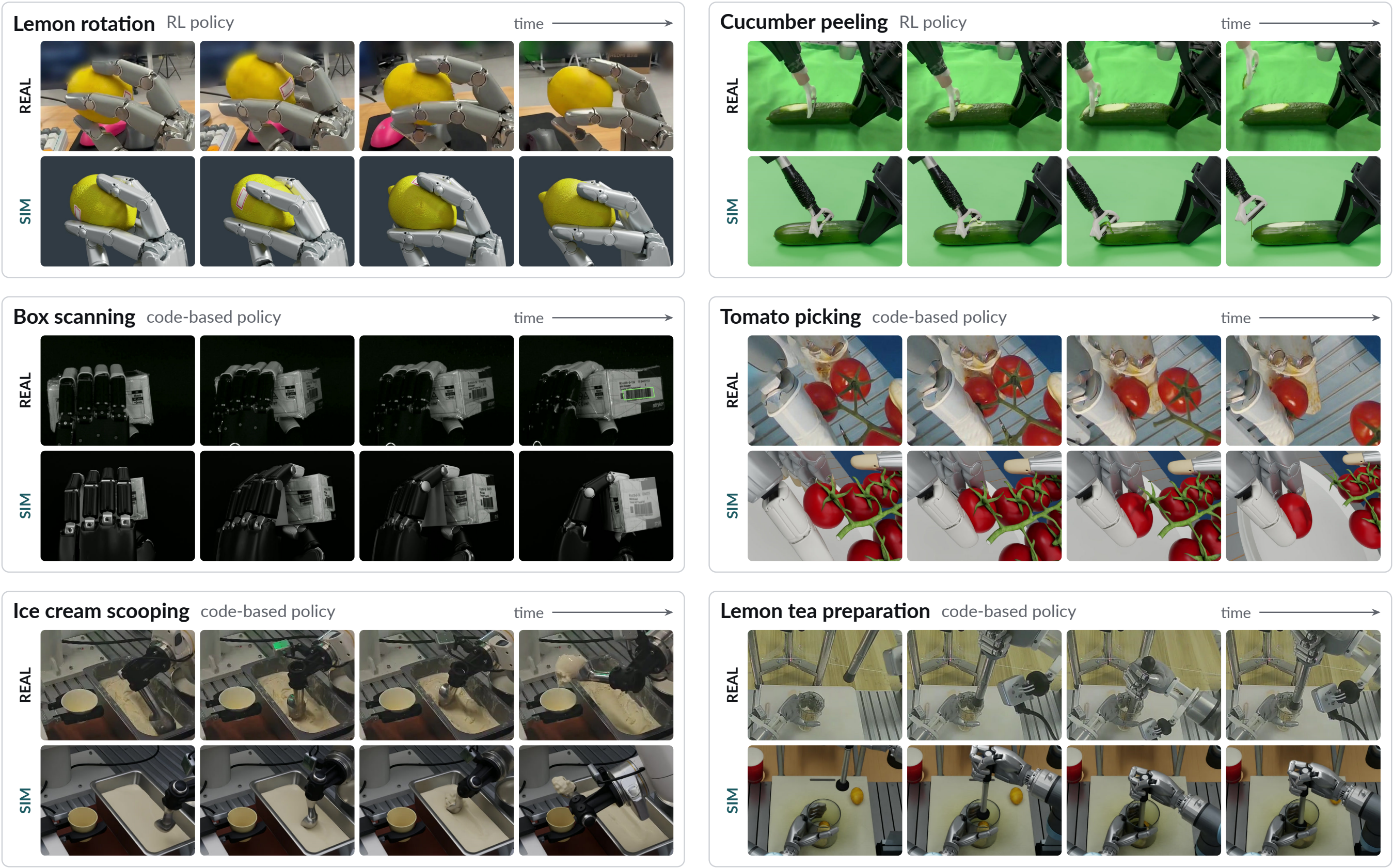

**Figure 6.** Hardware and simulation for the six tasks in Table 2. For each task, the top row shows the robot (REAL) and the bottom row the same frozen policy in LitchiCore (SIM); time runs from left to right, and frames are matched by action phase rather than by time. For tomato picking and lemon tea, robot poses in simulation were retargeted for visualization while the simulated object trajectories were kept.

**Protocol.** Each policy was frozen and then executed in simulation and on hardware under matched initial conditions, observation timing, action limits, and success criteria. No reported hardware trial was used for policy training. Success required completing the full task: rotating a lemon in hand for about 30 s without external support; removing a cucumber strip of the prescribed size; holding a medicine box upright until an overhead scanner read its barcode; detaching one cherry tomato from its cluster; transferring a scoop of ice cream from the tray into a cup held by the other arm; and, for lemon tea, muddling lemon in a glass, adding tea from a dispenser, and pouring the drink into a serving cup.

**Results.** Policies succeeded in 99 of 120 held-out trials (82.5%, Table 2). The two RL policies succeeded in 49 of 50 trials (98%), and the four code-based policies in 50 of 70 (71.4%). Among code-based tasks, success ranged from 45% for lemon tea preparation to 95% for ice cream scooping. Of the 21 failures, 20 occurred with code-based policies, and 11 of those in lemon tea preparation, the longest task with three sequential stages.

**What makes transfer easier.** Two factors help. First, code-based policies act on feedback rather than on a trajectory memorized in simulation: the box is held until the scanner reads its barcode, and the dispenser is released when the estimated mass plus the predicted residual discharge reaches the target. Such a rule needs the simulator to be right in kind—which response follows which command, and in what order—while measured feedback corrects errors in amount at run time. Simulation then serves to check the stage logic and tune a few thresholds, not to shape a high-dimensional controller. Their lower pooled rate (71.4% versus 98%) is not a like-for-like comparison, since they were used for the longer, multi-stage tasks. Second, physical modalities have a relatively small domain gap. Depth, contact force, tactile readings, and proprioception depend mainly on geometry and loads that LitchiCore computes and calibrates (Sec. 5.4), so their simulated and real values stay close. Separating such physical state from appearance has likewise made learned world action models more data-efficient [74].

**Scope.** These six tasks close the full real-to-sim-to-real loop on hardware. The remaining tasks have passed level 1 only: their solvers reproduce recorded responses, but no policy trained on them has yet been tested on a robot. That is the next step (Sec. 3.5).

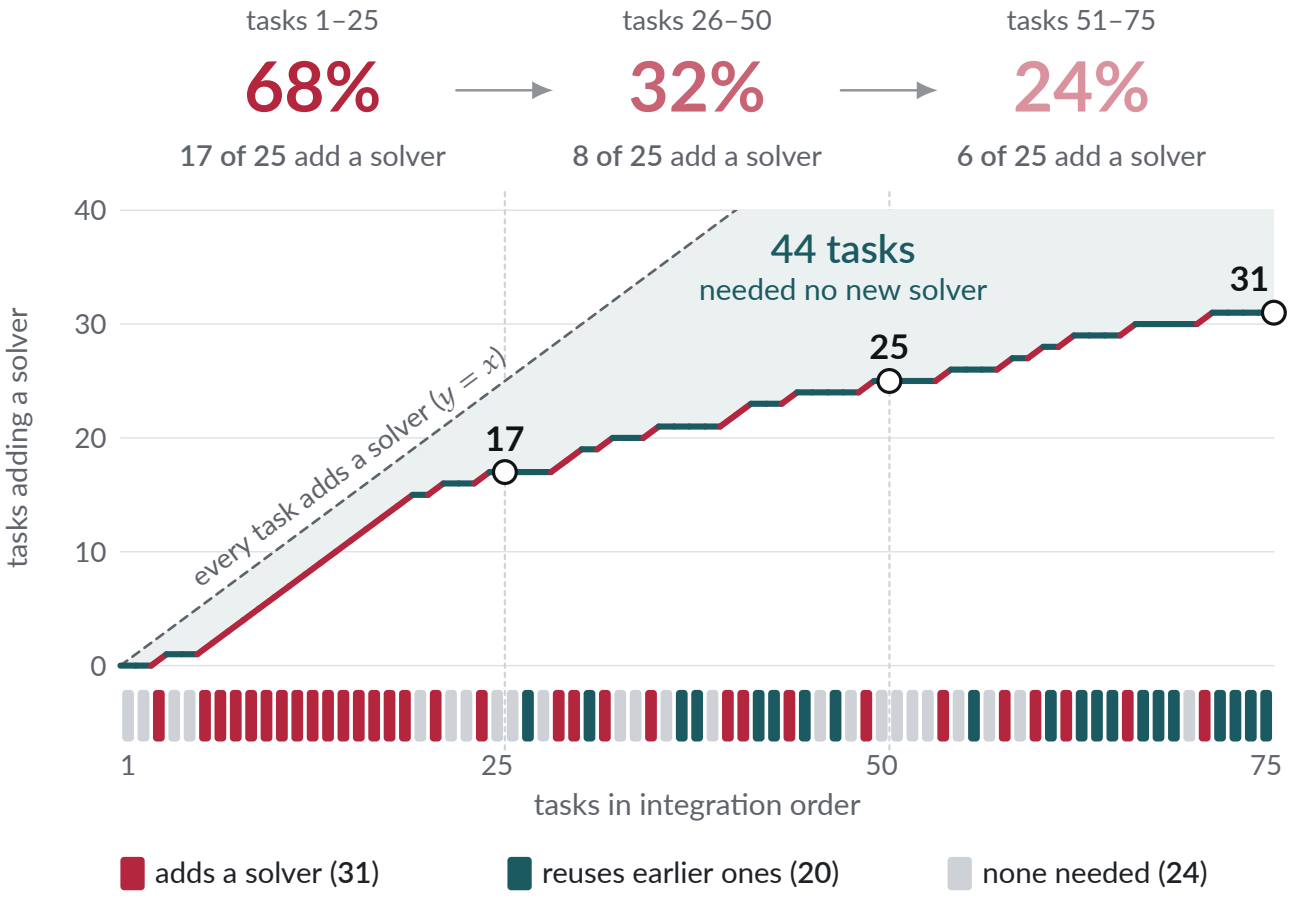

**Figure 7.** Solver introductions over 75 tasks in integration order. Top: share of tasks in each block of 25 that added at least one new LitchiCore solver. Middle: cumulative count, with red steps for tasks that added a solver; the shaded gap to the dashed line $y = x$ counts tasks that needed none. Bottom: one cell per task, in the same order.

### 6.2 Q2: Solver Reuse Across 75 Tasks

**Setup.** We order the 75 registered tasks by integration date, breaking ties by catalog order. At one fixed revision, we inspect each task's default configuration and include every LitchiCore solver defined in Sec. 5.3, including those used by a single task. A task counts as introducing a solver if it uses at least one solver absent from all earlier tasks.

**Results.** Of the 75 tasks, 31 introduced a new solver (Fig. 7). The share fell from 17 of the first 25 tasks (68%) to 8 of the next 25 (32%) and 6 of the final 25 (24%). Of the other 44 tasks, 20 used only solvers introduced earlier and 24 used no LitchiCore solver by default; 7 of the 31 tasks that introduced a solver also reused an earlier one. As tasks accumulate, the mechanisms they require increasingly overlap, and later tasks are covered more often by solvers already in the library. Because tasks enter in integration order rather than at random, part of this decline may also reflect which tasks were integrated later. The 31 introducing tasks wrote 35 solvers, each exactly once, and together the 75 tasks make 70 uses of them. The share of these uses that reuse an earlier solver rose from 0% in the first 25 tasks to 58% in the next 25 and 80% in the last 25, while the number of uses per block held steady or grew (21, 19, and 30). Most of this reuse falls on a few solvers: the eight of Fig. 4 account for 28 of the 35 reuses (Fig. 5).

### 6.3 Q3: Time to Build a New Simulation

**Revised protocol.** We revised the protocol of Version 1 of this report to address two limitations. First, AI agents alone selected and specified the original tasks, and the resulting tasks were too simple to capture the complexity of real-world manipulation. We now define each task, and build its simulation, from a video of a real human demonstration identified through randomized search. Second, a simulation was originally accepted, and timing stopped, as soon as it passed a predefined set of programmatic checks. Because the coding agents could see these checks, the protocol inadvertently encouraged them to optimize for a few measurable criteria, potentially at the expense of physical plausibility and fidelity to the intended task. We therefore added a visual validation step. An AI agent and a human expert each compare the rendered simulation with the reference video, and a simulation is accepted only after both confirm that it faithfully captures the essential physical interactions in that video. The programmatic checks remain but no longer suffice on their own.

**Table 3.** Development time in minutes. Each row averages three paired trials of one task; the last row averages all 18 pairs. Reduction is relative to the Baseline mean.

| Task | Baseline | Extended | Reduction |
| --- | ---: | ---: | ---: |
| Straw insertion | 114.4 | 76.6 | 33.0% |
| Toothpaste | 36.4 | 25.9 | 28.9% |
| Yolk transfer | 20.8 | 16.8 | 19.2% |
| Sponge squeezing | 14.8 | 24.4 | −64.9% |
| Watercolor | 30.5 | 23.7 | 22.3% |
| Paper pickup | 22.1 | 16.4 | 25.8% |
| **All tasks** | **39.8** | **30.6** | **23.1%** |

To isolate the effect of library access on development time, we selected six tasks and ran three paired trials on each, for 18 pairs in total. Within a pair, two independent coding agents received the same task specification, an empty demo directory, and the same base simulation library. The *Baseline* agent implemented any missing physics itself; the *Extended* agent could also inspect or call LitchiCore's custom solvers. Timing began when an agent received the specification and ended when its simulation was accepted under the protocol above, so any revisions requested by the reviewers count toward development time.

Over all 18 pairs, access to custom solvers reduced the mean time to an accepted simulation from 39.8 min to 30.6 min, a saving of 9.2 min (23.1%; Table 3). The *Extended* agent finished sooner in 14 of the 18 pairs and achieved a lower mean time on five of the six tasks, saving the most on the hardest one (straw insertion, from 114.4 min to 76.6 min). Sponge squeezing is the exception: there the *Extended* agent was slower on average (24.4 min versus 14.8 min). *Baseline* outputs also showed visibly lower quality than *Extended* ones, including physically implausible behaviors; because such artifacts are difficult to quantify systematically, we note them here only qualitatively. Overall, gains vary across tasks and the sample is small, but building on reusable solvers shortened development on most tasks, and our inspection suggests that it also improved simulation quality.

## 7 Conclusion

LitchiCore treats physics as task-oriented: each task states the mechanisms it needs, the library supplies those it already has, and only the missing ones are built and calibrated against real measurements. Across 75 tasks, the share requiring a new solver fell from 68% to 24%, and on hardware, policies developed in LitchiCore succeeded in 99 of 120 held-out trials on six tasks. These are first results. Every solver passes replay consistency, but hardware transfer has so far been tested on six tasks, and extending that loop is our next priority. We will release LitchiCore as open source. Every task the community brings adds physics that all later tasks inherit, so each new task is cheaper to build and easier to trust. Together, we can grow simulation into a faithful rehearsal space for the physical world, where robots learn what they will do in real life.

## References

[1] I. Akinola, J. Xu, J. Carius, D. Fox, and Y. Narang. TacSL: A Library for Visuotactile Sensor Simulation and Learning. *IEEE Trans. Robot.*, 41:2645–2661, 2025.

[2] J. Bruce, M. Dennis, A. Edwards, et al. Genie: Generative Interactive Environments. In *ICML*, 2024.

[3] P. P. Camanho and C. G. Dávila. Mixed-Mode Decohesion Finite Elements for the Simulation of Delamination in Composite Materials. NASA/TM-2002-211737, 2002.

[4] Z. Cao, Z. Zhao, Z. Lu, et al. STRING: A Schema-Thinking Robot Agent That Learns from Embodied Experience in a Multiphysics World. *arXiv:2611.39251*, 2026.

[5] Y. Chebotar, A. Handa, V. Makoviychuk, et al. Closing the Sim-to-Real Loop: Adapting Simulation Randomization with Real World Experience. In *IEEE ICRA*, pages 8973–8979, 2019.

[6] K. Chen, S. Xie, U. Yoo, et al. RoboSimStudio: An Interactive Toolkit for Human and Agent Rapid Real2Sim of Robot Manipulation Tasks. *arXiv:2610.18835*, 2026.

[7] Q. Chen, A. Walsman, M. Memmel, et al. URDFormer: A Pipeline for Constructing Articulated Simulation Environments from Real-World Images. In *RSS*, 2024.

[8] E. Coumans and Y. Bai. PyBullet, a Python Module for Physics Simulation for Games, Robotics and Machine Learning. http://pybullet.org, 2016.

[9] T. Dai, J. Wong, Y. Jiang, et al. Automated Creation of Digital Cousins for Robust Policy Learning. In *CoRL*, volume 270 of *PMLR*, pages 4912–4943, 2024.

[10] Y. Feng, N. Leung, J. Wang, L. Yang, H. Qi, and P. Culbertson. A Minimalist Retargeting-Guided Reinforcement Learning Recipe for Dexterous Manipulation. In *CoRL*, 2026.

[11] Genesis Authors. Genesis: A Generative and Universal Physics Engine for Robotics and Beyond. https://github.com/Genesis-Embodied-AI/Genesis, 2024.

[12] J. Gu, F. Xiang, X. Li, et al. ManiSkill2: A Unified Benchmark for Generalizable Manipulation Skills. In *ICLR*, 2023.

[13] J. Gu et al. Real2Worlds2Real: Scaling Self-Improving Agentic Real2Sim2Real for Robot Manipulation. *arXiv:2611.31098*, 2026.

[14] X. Han, J. Yu, M. Liu, et al. RE$^3$SIM: Generating High-Fidelity Simulation Data via 3D-Photorealistic Real-to-Sim for Robotic Manipulation. In *IEEE ICRA*, 2026.

[15] A. Handa, A. Allshire, V. Makoviychuk, et al. DeXtreme: Transfer of Agile In-hand Manipulation from Simulation to Reality. In *IEEE ICRA*, pages 5977–5984, 2023.

[16] T. He, J. Gao, W. Xiao, et al. ASAP: Aligning Simulation and Real-World Physics for Learning Agile Humanoid Whole-Body Skills. In *RSS*, 2025.

[17] K. Hu, S. Hu, F. Hong, Z. Chen, and Z. Liu. Embodied Turing Machines: Stateful Code for Robot Recursive Self-Improvement. *arXiv:2610.12369*, 2026.

[18] Y. Hu, Y. Fang, Z. Ge, et al. A Moving Least Squares Material Point Method with Displacement Discontinuity and Two-Way Rigid Body Coupling. *ACM Trans. Graph.*, 37(4), 2018.

[19] Z. Huang, Y. Hu, T. Du, et al. PlasticineLab: A Soft-Body Manipulation Benchmark with Differentiable Physics. In *ICLR*, 2021.

[20] J. Hwangbo, J. Lee, A. Dosovitskiy, et al. Learning Agile and Dynamic Motor Skills for Legged Robots. *Science Robotics*, 4(26), 2019.

[21] K. M. Jatavallabhula, M. Macklin, F. Golemo, et al. gradSim: Differentiable Simulation for System Identification and Visuomotor Control. In *ICLR*, 2021.

[22] C. E. Jimenez, J. Yang, A. Wettig, et al. SWE-bench: Can Language Models Resolve Real-World GitHub Issues? In *ICLR*, 2024.

[23] K. Kedia, T. G. W. Lum, J. Bohg, and K. Liu. SimToolReal: An Object-Centric Policy for Zero-Shot Dexterous Tool Manipulation. In *RSS*, 2026.

[24] N. Koenig and A. Howard. Design and Use Paradigms for Gazebo, an Open-Source Multi-Robot Simulator. In *IEEE/RSJ IROS*, 2004.

[25] Y. Kuang, J. Wang, Y. Sun, et al. Learning Adaptable Dexterous Skills via Hybrid Dexterous Mimicking. *arXiv:2610.28628*, 2026.

[26] A. Kumar, Z. Fu, D. Pathak, and J. Malik. RMA: Rapid Motor Adaptation for Legged Robots. In *RSS*, 2021.

[27] L. Le et al. Articulate-Anything: Automatic Modeling of Articulated Objects via a Vision-Language Foundation Model. In *ICLR*, 2025.

[28] C. Li, R. Zhang, J. Wong, et al. BEHAVIOR-1K: A Benchmark for Embodied AI with 1,000 Everyday Activities and Realistic Simulation. In *CoRL*, 2022.

[29] Z. Li, Y. Jin, X. Liu, et al. HARBOR: A Harness Framework for Agentic Robot Reinforcement Learning. *arXiv:2606.08610*, 2026.

[30] J. Liang, W. Huang, F. Xia, et al. Code as Policies: Language Model Programs for Embodied Control. In *IEEE ICRA*, pages 9493–9500, 2023.

[31] Y. Liang et al. EMPIRIC: Experiment-Driven Learning of Residual World Models for Robot Planning. *arXiv:2609.35047*, 2026.

[32] Q. Liao, Y. Shao, J. Long, et al. SuperMimic: Scaling Humanoid Whole-Body Control with One Differentiable World Model. In *CoRL*, 2026.

[33] X. Lin, Y. Wang, J. Olkin, and D. Held. SoftGym: Benchmarking Deep Reinforcement Learning for Deformable Object Manipulation. In *CoRL*, 2020.

[34] H. Lou, R. Yang, W. Zhong, et al. DexNinja: Learning Robust Dexterous Cutting Policy with a Real-to-Sim-to-Real Data Engine. In *CoRL*, 2026.

[35] Y. J. Ma, W. Liang, G. Wang, et al. Eureka: Human-Level Reward Design via Coding Large Language Models. In *ICLR*, 2024.

[36] M. Macklin. Warp: A High-Performance Python Framework for GPU Simulation and Graphics. NVIDIA GPU Technology Conference (GTC), 2022.

[37] V. Makoviychuk, L. Wawrzyniak, Y. Guo, et al. Isaac Gym: High Performance GPU Based Physics Simulation For Robot Learning. In *NeurIPS Datasets and Benchmarks*, 2021.

[38] A. Mandlekar, S. Nasiriany, B. Wen, et al. MimicGen: A Data Generation System for Scalable Robot Learning using Human Demonstrations. In *CoRL*, volume 229 of *PMLR*, pages 1820–1864, 2023.

[39] M. Memmel, A. Wagenmaker, C. Zhu, D. Fox, and A. Gupta. ASID: Active Exploration for System Identification in Robotic Manipulation. In *ICLR*, 2024.

[40] M. Mittal, C. Yu, Q. Yu, et al. Orbit: A Unified Simulation Framework for Interactive Robot Learning Environments. *IEEE Robot. Autom. Lett.*, 8(6):3740–3747, 2023.

[41] M. Mittal, P. Roth, J. Tigue, et al. Isaac Lab: A GPU-Accelerated Simulation Framework for Multi-Modal Robot Learning. *arXiv:2511.04831*, 2025.

[42] J. J. Monaghan. Smoothed Particle Hydrodynamics. *Annual Review of Astronomy and Astrophysics*, 30:543–574, 1992.

[43] Y. Narang, K. Van Wyk, A. Mousavian, and D. Fox. Interpreting and Predicting Tactile Signals via a Physics-Based and Data-Driven Framework. In *RSS*, 2020.

[44] G. Nehme et al. RoboBuilder: Agentic Robot Co-Design with Real-world Video Feedback in the Loop. *arXiv:2611.23855*, 2026.

[45] NVIDIA. Cosmos World Foundation Model Platform for Physical AI. *arXiv:2501.03575*, 2025.

[46] OpenAI, M. Andrychowicz, B. Baker, et al. Learning Dexterous In-Hand Manipulation. *Int. J. Robot. Res.*, 39(1):3–20, 2020.

[47] L. Pinto, M. Andrychowicz, P. Welinder, W. Zaremba, and P. Abbeel. Asymmetric Actor Critic for Image-Based Robot Learning. In *RSS*, 2018.

[48] A. Raistrick, L. Lipson, Z. Ma, et al. Infinite Photorealistic Worlds Using Procedural Generation. In *IEEE/CVF CVPR*, 2023.

[49] A. Rajeswaran, V. Kumar, A. Gupta, et al. Learning Complex Dexterous Manipulation with Deep Reinforcement Learning and Demonstrations. In *RSS*, 2018.

[50] F. Ramos, R. C. Possas, and D. Fox. BayesSim: Adaptive Domain Randomization via Probabilistic Inference for Robotics Simulators. In *RSS*, 2019.

[51] N. Ranawaka, J. Wong, et al. SimFoundry: Modular and Automated Scene Generation for Policy Learning and Evaluation. *arXiv:2606.28276*, 2026.

[52] G. Rill, T. Schaeffer, and M. Schuderer. LuGre or not LuGre. *Multibody Syst. Dyn.*, 60:191–218, 2024.

[53] M. Savva, A. Kadian, O. Maksymets, et al. Habitat: A Platform for Embodied AI Research. In *IEEE/CVF ICCV*, 2019.

[54] J. Schulman, P. Moritz, S. Levine, M. I. Jordan, and P. Abbeel. High-Dimensional Continuous Control Using Generalized Advantage Estimation. In *ICLR*, 2016.

[55] J. Schulman, F. Wolski, P. Dhariwal, A. Radford, and O. Klimov. Proximal Policy Optimization Algorithms. *arXiv:1707.06347*, 2017.

[56] G. Shi. From Sim2Real 1.0 to 4.0 for Humanoid Whole-Body Control and Loco-Manipulation. CVPR 2025 Workshop talk, 2025. Updated with agentic sim2real, Dec. 2026.

[57] L. X. Shi, Z. Hu, T. Z. Zhao, et al. Yell At Your Robot: Improving On-the-Fly from Language Corrections. In *RSS*, 2024.

[58] Z. Si and W. Yuan. Taxim: An Example-Based Simulation Model for GelSight Tactile Sensors. *IEEE Robot. Autom. Lett.*, 7(2):2361–2368, 2022.

[59] Z. Si, G. Zhang, Q. Ben, et al. DIFFTACTILE: A Physics-Based Differen-

tiable Tactile Simulator for Contact-Rich Robotic Manipulation. In *ICLR*, 2024.

[60] N. Sobanbabu, G. He, T. He, Y. Yang, and G. Shi. Sampling-Based System Identification with Active Exploration for Legged Robot Sim2Real Learning. In *CoRL*, 2025.

[61] D. Sulsky, Z. Chen, and H. L. Schreyer. A Particle Method for History-Dependent Materials. *Computer Methods in Applied Mechanics and Engineering*, 118(1–2):179–196, 1994.

[62] S. Tao, F. Xiang, A. Shukla, et al. Demonstrating GPU Parallelized Robot Simulation and Rendering for Generalizable Embodied AI with ManiSkill3. In *RSS*, 2025.

[63] R. Tedrake and the Drake Development Team. Drake: Model-Based Design and Verification for Robotics. https://drake.mit.edu, 2019.

[64] The Newton Contributors. Newton: GPU-Accelerated Physics Simulation for Robotics and Simulation Research. Software, 2026. Version 1.7.0.

[65] G. Tiboni, K. Arndt, and V. Kyrki. DROPO: Sim-to-real transfer with offline domain randomization. *Robot. Auton. Syst.*, 166:104432, 2023.

[66] J. Tobin, R. Fong, A. Ray, J. Schneider, W. Zaremba, and P. Abbeel. Domain Randomization for Transferring Deep Neural Networks from Simulation to the Real World. In *IEEE/RSJ IROS*, pages 23–30, 2017.

[67] E. Todorov, T. Erez, and Y. Tassa. MuJoCo: A Physics Engine for Model-Based Control. In *IEEE/RSJ IROS*, pages 5026–5033, 2012.

[68] M. Torne, A. Simeonov, Z. Li, et al. Reconciling Reality through Simulation: A Real-to-Sim-to-Real Approach for Robust Manipulation. In *RSS*, 2024.

[69] L. Wang, Y. Ling, Z. Yuan, et al. GenSim: Generating Robotic Simulation Tasks via Large Language Models. In *ICLR*, 2024.

[70] S. Wang, M. Lambeta, P.-W. Chou, and R. Calandra. TACTO: A Fast, Flexible, and Open-Source Simulator for High-Resolution Vision-Based Tactile Sensors. *IEEE Robot. Autom. Lett.*, 7(2):3930–3937, 2022.

[71] W. Wang, F. Wei, S. Xu, et al. TwinScaler: Scaling Up Real-world Robot Demonstrations via Automated Digital Twin Reconstruction, Identification, and Simulation. *arXiv:2611.41005*, 2026.

[72] Y. Wang, Z. Xian, F. Chen, et al. RoboGen: Towards Unleashing Infinite Data for Automated Robot Learning via Generative Simulation. In *ICML*, 2024.

[73] F. Xiang, Y. Qin, K. Mo, et al. SAPIEN: A SimulAted Part-Based Interactive ENvironment. In *IEEE/CVF CVPR*, pages 11094–11104, 2020.

[74] T. Xin, W. Zhong, B. Hu, et al. PrismWAM: Decoupling State Representations in World Action Models. *arXiv:2610.26564*, 2026.

[75] N. Yan, S. Wang, X. Shen, et al. Tac2Real: Reliable and GPU Visuotactile Simulation for Online Reinforcement Learning and Zero-Shot Real-World Deployment. In *ECCV*, pages 225–243, 2026.

[76] J. Yang, C. E. Jimenez, A. Wettig, et al. SWE-agent: Agent-Computer Interfaces Enable Automated Software Engineering. In *NeurIPS*, 2024.

[77] Y. Yang, F.-Y. Sun, L. Weihs, et al. Holodeck: Language Guided Generation of 3D Embodied AI Environments. In *IEEE/CVF CVPR*, 2024.

[78] H. Yu, H. Li, S. Li, et al. RoboDoctor: Training-Free Recursive Self-Improvement for Robot Policies. *arXiv:2610.35604*, 2026.

[79] J. Yu, L. Fu, H. Huang, et al. Real2Render2Real: Scaling Robot Data Without Dynamics Simulation or Robot Hardware. In *CoRL*, pages 547–577, 2025.

[80] K. Zakka, B. Tabanpour, Q. Liao, et al. Demonstrating MuJoCo Playground. In *RSS*, 2025.

[81] L. Zha, Y. Cui, L.-H. Lin, et al. Distilling and Retrieving Generalizable Knowledge for Robot Manipulation via Language Corrections. In *IEEE ICRA*, 2024.

[82] W. Zhong, T. Xin, J. Zhong, et al. Litchi: A Multiscale Agentic Simulator for Physical AI. *arXiv:2612.38163*, 2026.